\documentclass[letterpaper,journal]{IEEEtran}
\usepackage[utf8]{inputenc}
\usepackage{amsmath,amsfonts}
\usepackage{array,booktabs,makecell,multirow}
\usepackage{graphicx,adjustbox,stfloats}
\usepackage{cite,url,xcolor}
\usepackage{fontawesome}
\ifdefined\pdfglyphtounicode
  \InputIfFileExists{glyphtounicode-cmex.tex}{}{}
\fi
\ifdefined\pdfinfoomitdate\pdfinfoomitdate=1\relax\fi
\ifdefined\pdftrailerid\pdftrailerid{}\fi
\ifdefined\pdfsuppressptexinfo\pdfsuppressptexinfo=15\relax\fi
\ifdefined
\fi
\title{\fontsize{18}{28}\selectfont
GateMark: Protection-Aware Hierarchical Verification\\
for Open-World Face-Swap Detection}

\newcommand{\corresponding}{\textsuperscript{\faEnvelopeO}}
\author{%
  Ziyuan~He\textsuperscript{1},
  Zhiqing~Guo\textsuperscript{1}\,\corresponding,
  Qiang~Liu\textsuperscript{1,2},
  Jiyou~Chen\textsuperscript{3},
  Gaobo~Yang\textsuperscript{4},
  Tongliang~Liu\textsuperscript{5}\\[1pt]
  {\fontsize{10.5}{12.5}\selectfont
  \textsuperscript{1}School of Computer Science and Technology, Xinjiang University, Urumqi, China\\
  \textsuperscript{2}School of Microelectronics, Tianjin University, Tianjin, China\\
  \textsuperscript{3}School of Computer Science and Technology, Hengyang Normal University, Hengyang, China\\
  \textsuperscript{4}College of Computer Science and Electronic Engineering, Hunan University, Changsha, China\\
  \textsuperscript{5}Sydney AI Centre, School of Computer Science, Faculty of Engineering, The University of Sydney, Sydney, Australia\par}%
\thanks{E-mail: 107556526386@stu.xju.edu.cn (Ziyuan He).}%
\thanks{\corresponding\ Corresponding author: Zhiqing Guo.}%
\thanks{This work was supported in part by the National Natural Science
Foundation of China (Grants 62462060 and 62302427) and the Central Government
Guides Local Science and Technology Development Fund Projects
(Grant ZYYD2026ZY21).}%
}

\IEEEaftertitletext{\vspace{-2\baselineskip}}
\begin{document}
\maketitle
\renewcommand{\figurename}{Fig.}

\begin{abstract}
In open-world settings, face images may have unknown protection status and may have been manipulated by unseen face-swapping models. These conditions cause two main problems for existing watermark-based forensic methods: they may misinterpret a missing watermark in unprotected images as malicious removal (yielding false positives), or they may misinterpret an intact watermark in swapped face images as a sign of authenticity (yielding false negatives).
In this paper, we propose GateMark, a protection-aware hierarchical framework that checks for valid protection evidence before assessing manipulation. GateMark embeds two interrelated watermarks, which carry provenance information and authentication information bound to the facial identity, respectively. Using only the input image, the framework first verifies whether it is protected and labels images that fail this check as “unverifiable” rather than forged. For images that pass protection verification, GateMark combines message consistency checks between the two watermarks with their cross-region spatial complementarity to determine whether the watermark evidence is damaged and provide interpretable spatial evidence.
In addition, GateMark checks identity consistency after the input image passes the watermark integrity check. Even if the watermark in a face-swapped image remains intact, GateMark can detect the forgery from a mismatch between the two identities.
Experiments demonstrate that GateMark reliably identifies images that it has watermarked. In tests with 11 unseen face-swapping methods, GateMark achieves an overall detection AUC above 99.3\% on both CelebA-HQ and FFHQ.
The code will be released at: \url{https://github.com/vpsg-research/GateMark}.
\end{abstract}

\begin{IEEEkeywords}
Deepfake Detection, Proactive Forensics, Open-World Verification, Media Provenance, Face Swapping.
\end{IEEEkeywords}

\section{Introduction}
\label{sec:introduction}
\begin{figure}[t]
    \centering
    \includegraphics[width=\columnwidth, keepaspectratio]{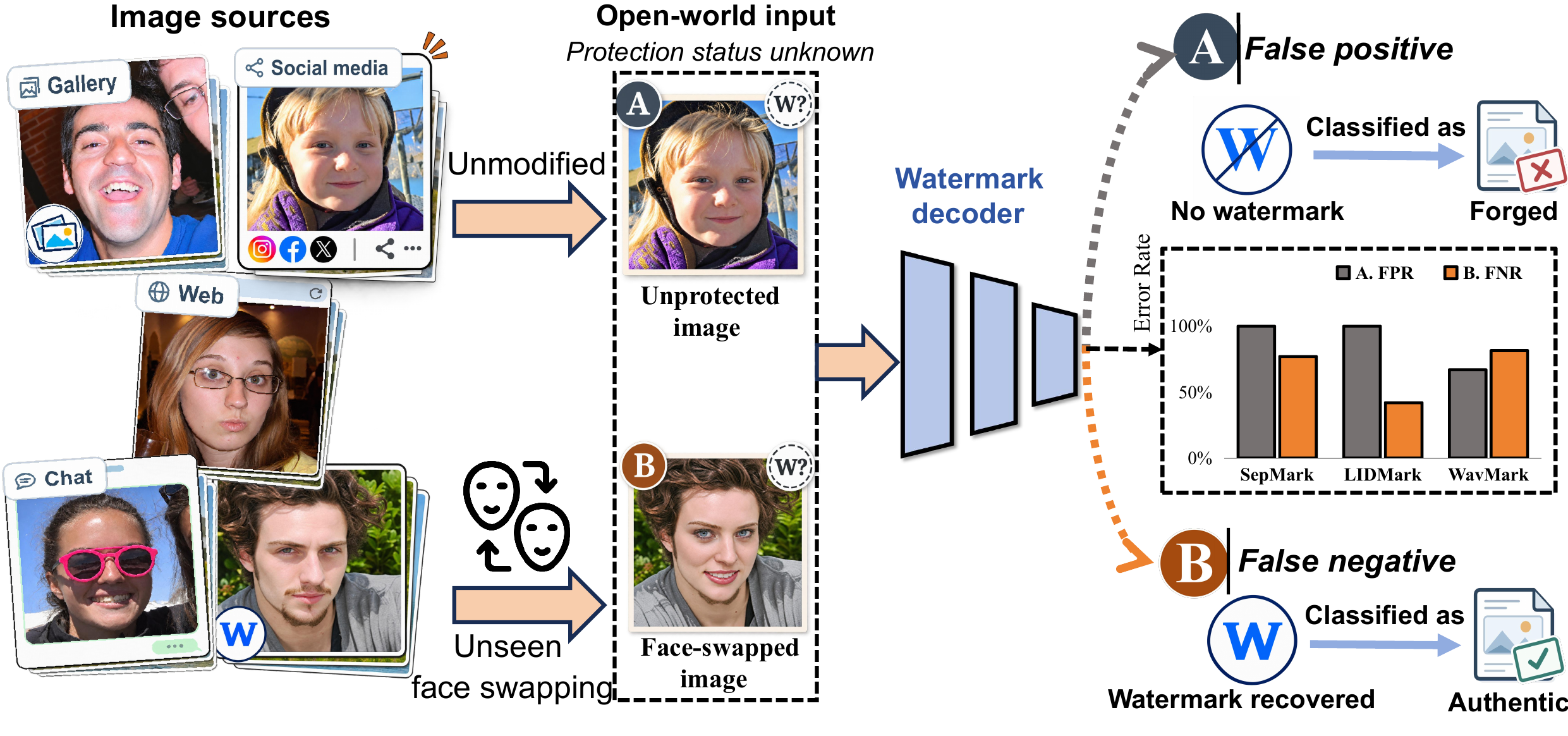}
\caption{Two failure cases when using watermarks to detect face swaps
in the open world. The inset compares SepMark, LIDMark, and WavMark
in terms of false positive rates in case A and false negative rates
in case B.}
    \label{fig:1}
\end{figure}

\IEEEPARstart{T}{he} rapid advancement of generative models has
substantially lowered the barrier to creating highly realistic facial
images and videos, accelerating the proliferation of
deepfakes~\cite{survey}. Among deepfake techniques, face
swapping~\cite{canonswap} is particularly deceptive because it replaces
a person's identity while largely preserving the surrounding scene and
head pose, making fabricated content appear
visually coherent. When misused, face-swapping techniques can threaten privacy, likeness rights, and personal reputation, while facilitating impersonation and the spread of misinformation~\cite{gambin2024deepfakes}. As face-swapping
models continue to evolve and become more accessible, reliable
authenticity assessment and provenance verification for facial media
have become increasingly important.

Passive detection and proactive forensics are two major approaches to deepfake detection. Passive detection methods identify facial forgeries by analyzing visual artifacts and statistical inconsistencies introduced by manipulation\cite{guo2023constructing,guo2023ldfnet}. However, such post hoc analysis alone is often insufficient to establish the provenance of the original image.
In contrast, proactive forensic methods embed watermarks in authentic facial images before release to support subsequent source tracing and forgery detection. For source tracing, robust watermarks are designed to withstand face swapping so that the embedded message can still be recovered from the manipulated image~\cite{chen2026diffswaptracker,diffmark}.
For detection, semi-fragile watermarks are designed to be decoded correctly after benign processing but to yield decoding errors after face swapping~\cite{facesigns,fractalforensics}.
However, these methods require prior knowledge of the reference, which is often unavailable in practice.
This calls for blind detection methods that use only the input image to identify forgeries.
Existing blind-detection methods include comparing messages recovered by separate tracing and detection branches~\cite{sepmark,kad}, checking whether the watermark pattern remains intact after decoding ~\cite{bifpro,wavelet}, and recovering facial landmarks~\cite{lampmark,all} or identity features~\cite{wang2023robust, jiang2025proactive} from the watermark and comparing them with features extracted from the input face.
Although blind detection does not require an external reference, existing studies still use idealized experimental settings.
First, existing methods typically embed watermarks in the original images before testing, so the protection status of those images is known in advance. In practice, the system does not know whether an input image ever carried the method’s watermark.
Second, strong performance on the face swapping models used during training does not guarantee comparable performance on unseen models.
For example, in case A of Fig.~\ref{fig:1}, an authentic image fails watermark verification because it never carried the method’s watermark.
If the system attributes this failure to image
manipulation, it will wrongly classify the authentic image as
forged.
In case B, an unknown face-swapping model has replaced
the face, but the original watermark may still be recovered
correctly. If the system assumes that successful watermark
recovery means the image is authentic, it will wrongly classify
the face-swapped image as authentic.
We also tested existing proactive forensic methods, such as SepMark~\cite{sepmark}, LIDMark~\cite{all}, and WavMark~\cite{wavelet}, and found that they have high false positive rates in case A and high false negative rates in case B.

We argue that blind detection in open-world settings should first verify whether the input image ever carried the method’s watermark. After protection is confirmed, manipulation is assessed by checking whether the watermark remains intact. In addition, some unseen models may replace the face while leaving the watermark intact. Detecting such face swaps also requires verifying whether the face under examination has the same identity as the original face. To enable this verification without the original image, an identity reference should be embedded in the watermark.

In this work, we distill the above insights and propose GateMark,
a protection-aware hierarchical framework for proactive face-swapping
forensics in open-world settings.
GateMark sequentially verifies protection status, watermark-evidence
integrity, and identity consistency.
The framework embeds two interrelated watermarks in complementary semantic regions. The provenance watermark carries a context-derived identifier to verify the image’s protection status. The identity-authentication watermark links this identifier to the facial identity at embedding time, providing an identity reference for subsequent content verification.  In addition, we introduce a watermark perception module (WPM) to characterize the spatial responses of both watermarks, providing interpretable spatial evidence for verifying protection status and assessing watermark integrity. During verification, GateMark recovers the watermarks and reconstructs the required references using only the input image. It first combines provenance information with spatial evidence to verify protection status and labels inputs that fail this check as Unverifiable rather than forged. For images that pass protection verification, the framework determines whether the watermark evidence is damaged. If no damage is detected, GateMark further compares the watermark-bound identity with the current facial identity to detect identity replacement even when the watermark remains recoverable.
Our contributions can be summarized as follows:
\begin{itemize}
\item
We propose GateMark, a protection-aware hierarchical framework for
open-world proactive face-swapping forensics. Using only the input image, it verifies the protection status before assessing whether it has been manipulated, reducing the risk of misclassifying unprotected authentic images as forged.
\item
We design a complementary dual-region watermark mechanism that links provenance information with facial identity and provides interpretable evidence of watermark integrity through cross-watermark message checks and spatial complementarity. The embedded identity reference enables GateMark to detect face swaps even when the watermark remains intact.
\item
Experiments on CelebA-HQ and FFHQ show that GateMark generalizes well to 11 unseen face-swapping methods despite using only benign image distortions and no face-swapped samples during training.
\end{itemize}

The remainder of this paper is organized as follows. Section~\ref{sec:related_work} reviews the related work on proactive forensics.
Section~\ref{sec:methodology} presents the proposed framework in detail. Section~\ref{sec:experiments} describes the experimental setup and reports the evaluation results. Section~\ref{sec:conclusion} concludes the paper.

\section{RELATED WORK}
\label{sec:related_work}

Proactive forensics involves embedding verifiable information in media before release to support subsequent forensic analysis.
For source tracing, FakeTagger~\cite{wang2021faketagger} uses channel coding to improve the recovery of embedded user identifiers from deepfakes.
Yu et al.~\cite{artificial01} show that artificial fingerprints embedded in training data can be recovered from generated images to identify the model that produced them.
WaveGuard~\cite{WaveGuard} also traces the source of manipulated facial images by recovering a watermark embedded in high-frequency wavelet subbands.
To improve watermark robustness to facial manipulation, DiffMark~\cite{diffmark} uses a deepfake model to guide diffusion sampling during watermark embedding. By contrast, DiffSwap-Tracker~\cite{chen2026diffswaptracker} targets provenance tracing after face swapping with diffusion models, using a surrogate diffusion model to simulate such swaps during watermark training.

For forgery detection, FaceSigns~\cite{facesigns} and FaceGuard~\cite{faceguard} use a semi-fragile watermark designed to decode correctly after benign processing but yield decoding errors after facial manipulation.
Similarly, FractalForensics~\cite{fractalforensics} uses a semi-fragile fractal watermark to detect facial manipulation and localizes the altered regions based on where decoding errors occur.
Wang et al.~\cite{wang2025toward,wang2026focus} instead employ knowledge distillation to transfer forgery-related features from a watermark extractor to a forgery discriminator.
To support both tasks, SepMark~\cite{sepmark} uses separate decoding branches for tracing and detection and compares their outputs to identify manipulation. KAD-Net~\cite{kad} trains its tracing and detection branches independently, with the detection branch focusing on subtle changes in facial structure. An alternative is to use a separate watermark for each task. WavMark~\cite{wavelet} embeds a robust bit watermark for source tracing and a semi-fragile image watermark for forgery detection. BiFPro~\cite{bifpro} uses fragile watermarking for detection when the protected face is the donor and robust watermarking for tracing when it is the target.

When detection relies on watermark damage, a face swap that leaves the watermark intact may go undetected.
An alternative is to verify whether the recovered watermark is consistent with the facial content of the input image.
LampMark~\cite{lampmark} embeds a binary watermark derived from the original facial landmarks and detects manipulation by comparing the recovered watermark with one computed from the landmarks of the input face. Similarly, LIDMark~\cite{all} uses facial landmarks to detect and localize manipulation and embeds a source identifier in the same watermark for tracing. He et al.~\cite{segfacemark} use a key derived from facial identity features to encrypt facial structure information and detect manipulation by checking for inconsistencies in identity or structure. By contrast, Zhao et al.~\cite{zhao2023proactive} embed a watermark in facial identity features and detect face swaps by checking whether it remains present. Wang et al.~\cite{wang2023robust} instead derive a perceptual watermark directly from facial identity features. Jiang et al.~\cite{jiang2025proactive} embed correlated watermarks in facial identity and attribute features and detect manipulation by checking the correlation between the decoded attribute watermark and the extracted identity vector.

\begin{figure*}[t]
    \centering
    \makeatletter
    \ifdefined\Gread@transgroupfalse
      \let\Gread@transgrouptrue\Gread@transgroupfalse
    \fi
    \makeatother
    \adjustbox{max width=\textwidth}{
        \includegraphics{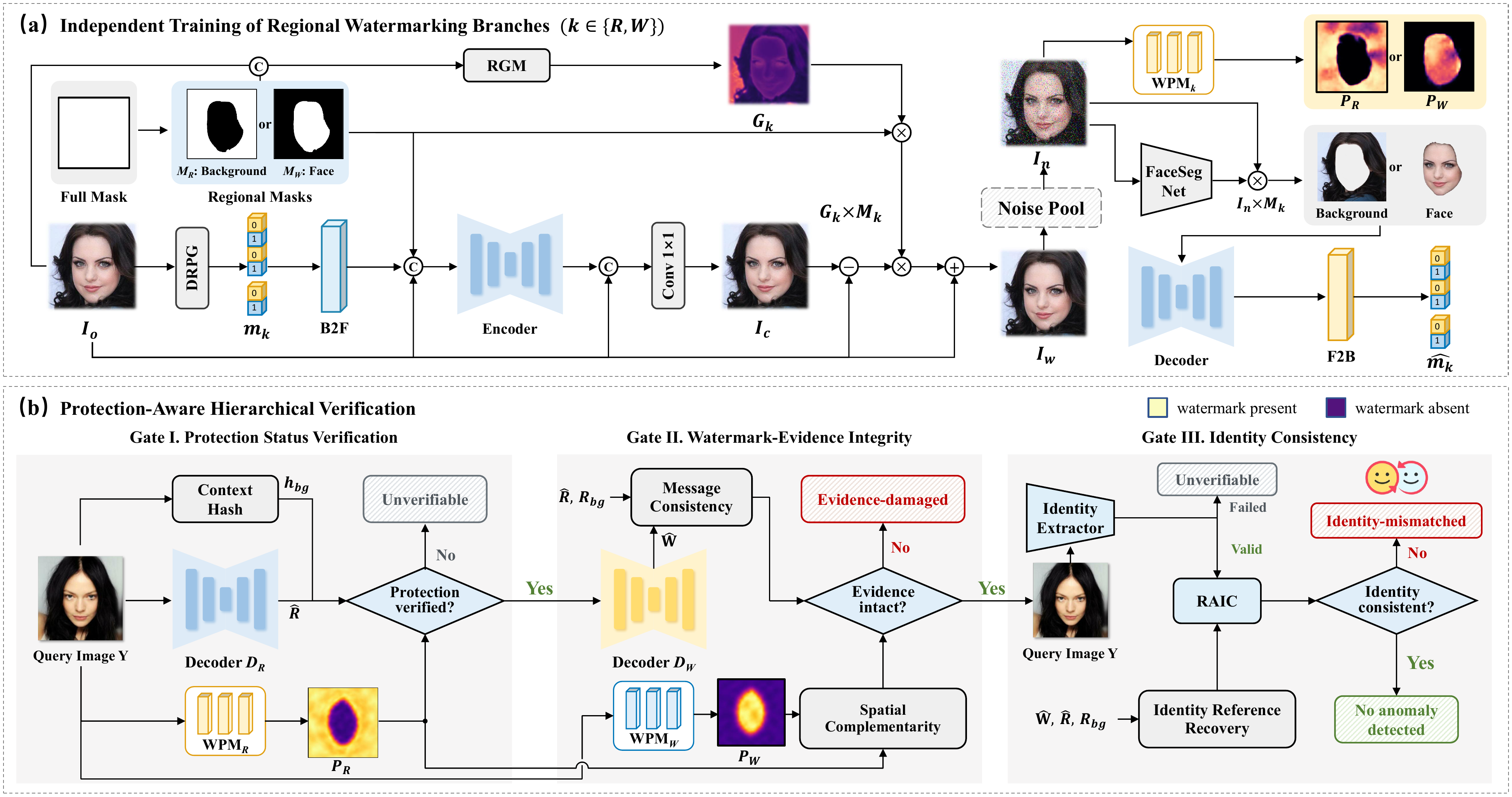}
    }
\caption{Overview of GateMark.
(a) We train the two watermarking branches independently
using the same procedure. To protect an image, GateMark
sequentially embeds the provenance watermark \(R\) and
the identity-authentication watermark \(W\) in the
non-facial and facial regions, respectively.
(b) Using only the query image, GateMark verifies protection
status (Gate~I) and watermark integrity (Gate~II) based on
the decoded messages and spatial response maps generated
by the Watermark Perception Module (WPM). For images that
pass both gates, RAIC assesses facial identity consistency
(Gate~III).}

    \label{fig:3}
\end{figure*}

\begingroup
\addtolength{\baselineskip}{0pt plus 0.5pt}
Collectively, existing studies use watermark integrity or watermark–content consistency to detect manipulation, but neither is sufficient on its own in open-world settings. Face swapping may leave the watermark intact, while content comparison requires a reliable reference for the original face.~GateMark differs by formulating open-world proactive face-swapping forensics as a protection-aware hierarchical verification problem. It first confirms whether the input image was protected, then assesses watermark-evidence integrity, and finally verifies identity consistency using an identity reference recovered from the facial watermark. This design helps avoid conflating “no valid watermark” with “forged” and “watermark recovered” with “authentic,” reducing the risk of false positives on unprotected authentic images and false negatives on face-swapped images with intact watermarks. It thus provides a more reliable and interpretable basis for proactive face-swap detection in open-world settings.
\par
\endgroup

\section{METHODOLOGY}
\label{sec:methodology}
\subsection{Problem Formulation}
\label{sec:problem_formulation}
Let \(X\) denote an authentic face image and \(X^{p}\) its watermarked
version produced by GateMark. In open-world settings, the system does
not know in advance whether GateMark protected a given input image
\(Y\). We consider three types of input:
\begin{equation}
Y \in \left\{
Y_{\mathrm{u}},\;
\mathcal{T}(X^{p}),\;
\mathcal{F}(X^{p})
\right\}.
\label{eq:open_world_setting}
\end{equation}

Here, \(Y_{\mathrm{u}}\) denotes an image that GateMark did not protect.
It may be authentic or manipulated and may carry either no watermark
or a watermark from another system. The operator \(\mathcal{T}\) either
leaves \(X^{p}\) unchanged or applies benign processing to it.
The input \(\mathcal{F}(X^{p})\) is a face-swapped image produced by
applying an unknown face-swapping model \(\mathcal{F}\) to \(X^{p}\).
The face swap may damage the watermark evidence or leave it intact.

GateMark performs blind verification using only \(Y\) and fixed system
parameters. It does not require the original image, the original
watermark message, image-specific records, or an external identity
database. Let \(Q\) indicate whether GateMark can confirm that it
protected \(Y\), and let \(I\) indicate whether the watermark evidence
passes the integrity check. Define \(P=Q\land I\). GateMark checks
facial identity only when both checks pass. Let \(A\) indicate whether
the system can extract the features needed for identity comparison,
and let \(C\) indicate whether the current facial identity matches the
identity reference recovered from the watermark. The system returns one of four outcomes:
\begingroup
\medmuskip=2mu
\thickmuskip=3mu
\begin{equation}
\mathcal{V}(Y)=
\begin{cases}
\text{\textsc{Unverifiable}},        & \neg Q \lor (P\land\neg A),\\
\text{\textsc{Evidence-damaged}},    & Q\land\neg I,\\
\text{\textsc{Identity-mismatched}}, & P\land A\land\neg C,\\
\text{\textsc{No anomaly detected}}, & P\land A\land C.
\end{cases}
\label{eq:verification_output}
\end{equation}
\endgroup

\textsc{Unverifiable} indicates insufficient evidence to assess authenticity, whereas \textsc{No anomaly detected} indicates that all checks pass and no evidence of face swapping is found.

\subsection{Overall Framework}
\subsubsection{\textbf{\textit{Dual-Region Payload Generator}}}

Given an authentic face image \(X\), the dual-region payload generator
(DRPG) uses FaceSegNet~\cite{segface} to obtain the facial mask
\(M_f=\mathcal{S}(X)\). Its complement \(M_b=\mathbf{1}-M_f\) defines
the non-facial region. DRPG first constructs a 32-bit provenance
message \(R\) for the non-facial region. It then uses \(R\) and an
identity code from the original face to construct a 128-bit
authentication message \(W\) for the facial region.

The provenance message combines a 2-bit filename tag with a 30-bit
code derived from the non-facial region:
\begin{equation}
R=s_2(n_X)\parallel H_{\mathrm{bg}}^{30}(X,M_b),
\label{eq:background_payload}
\end{equation}
where \(\parallel\) denotes concatenation and \(n_X\) is the original
filename. The function \(s_2\) takes the first two bits of the SHA-256
digest of \(n_X\) as an auxiliary tag. The function
\(H_{\mathrm{bg}}^{30}\) converts DCT features from the non-facial
region into a 30-bit code using a learned linear hash mapping.
This mapping remains fixed after training.

DRPG uses a frozen MagFace model~\cite{magface} to extract identity
features from the aligned original face and converts them into a
96-bit identity code \(B_{96}(X)\). It then derives a 96-bit check
sequence \(C_{96}(R)\) from \(R\) using a fixed BCH-based encoding
rule and constructs the authentication message as
\begin{equation}
W=R\parallel\bigl(B_{96}(X)\oplus C_{96}(R)\bigr),
\label{eq:facial_payload}
\end{equation}
where \(\oplus\) denotes bitwise XOR. The first 32 bits of \(W\)
repeat \(R\) to support cross-region message consistency checks.
The remaining 96 bits link the original facial identity code to \(R\),
so the watermark itself carries the identity reference needed for
blind verification.

\subsubsection{\textbf{\textit{Regional Watermark Encoder}}}

GateMark employs two independently parameterized encoders for the
32-bit non-facial provenance message \(R\) and the 128-bit facial
authentication message \(W\). They follow the same processing
pipeline and operate sequentially: the provenance encoder receives
the original image \(X\), while the facial encoder receives the
intermediate image after embedding \(R\).
For each encoder, a bit-to-feature mapping module (B2F) transforms
the message into a spatial feature map matching the input image
resolution. This map is concatenated with the stage input image
and the corresponding region mask along the channel dimension,
then processed by a NAF U-Net~\cite{chen2022nafnet}.
Built from NAFBlocks, the backbone extracts multi-scale features
through progressive downsampling and fuses them through upsampling
and skip connections. Its output is concatenated with the stage
input image and passed through a \(1\times1\) convolution to
produce a candidate watermarked image \(I_c\).

\subsubsection{\textbf{\textit{Regional Gain Module}}}

The Regional Gain Module (RGM) spatially modulates the watermark
residual in each encoding stage. Given the stage input image
\(I_o\) and region mask \(M\), a lightweight convolutional predictor
produces a single-channel response map. The response is upsampled
to the input resolution, passed through a Sigmoid function, and
rescaled to obtain a gain map (\(G\in[0.1,1.5]\)). The module is
initialized to produce gains close to \(1\).
RGM scales the candidate residual \(I_c-I_o\) and restricts it
to the designated region:
\begin{equation}
I_w = I_o + M \odot G \odot (I_c-I_o),
\label{eq:rgm}
\end{equation}
where \(\odot\) denotes element-wise multiplication, with \(M\)
and \(G\) broadcast across image channels. Here, \(I_o\) and \(I_w\)
are the input and output of the current encoding stage.
The provenance branch uses \(M_b\) and is applied first; its output
then serves as the input to the facial authentication branch,
which uses \(M_f\). After embedding both watermarks, GateMark adaptively
scales the combined residual to preserve visual fidelity.

\subsubsection{\textbf{\textit{Regional Watermark Decoder}}}

Given an input image \(Y\), FaceSegNet~\cite{segface} predicts
the facial mask \(\widehat M_f=\mathcal S(Y)\), with
\(\widehat M_b=\mathbf{1}-\widehat M_f\).
The \(W\) and \(R\) decoders receive
\(Y\odot\widehat M_f\) and \(Y\odot\widehat M_b\), respectively.
Masking preserves the image resolution while restricting the
content available to each decoding branch.

Each masked input is processed by a NAF U-Net with the same
multi-scale structure as the corresponding encoder backbone.
A feature-to-bit mapping module (F2B) converts the output features
into continuous bit estimates. During verification, thresholding
these estimates at \(0.5\) yields the decoded messages
\(\widehat R\in\{0,1\}^{32}\) and
\(\widehat W\in\{0,1\}^{128}\).
The two decoders have independent parameters and share no
weights with the encoders.

\subsubsection{\textbf{\textit{Watermark Perception Module (WPM)}}}

We introduce a watermark perception module (WPM) to estimate the spatial distribution of the two watermarks. WPM comprises
two independently parameterized branches, WPM-R and WPM-W.
Both process the complete input image \(Y\) and predict
watermark-presence maps \(P_R\) and \(P_W\) for the non-facial
provenance watermark and the facial authentication watermark,
respectively.
Each branch adopts PIDNet-S~\cite{pidnet}, whose detail, context,
and boundary paths extract complementary spatial features.
The fused features feed a single-channel prediction head.
Spatial upsampling and Sigmoid activation yield a full-resolution
response map with values in \([0,1]\), representing the estimated
local presence of the corresponding watermark.
During training, the detail and boundary paths receive auxiliary
supervision; verification uses only the final fused maps.
The spatial response of \(P_R\) complements provenance message
verification in assessing protection status, while the spatial
complementarity between \(P_R\) and \(P_W\) provides interpretable
evidence for watermark integrity assessment.

\subsubsection{\textbf{\textit{Reliability-Aware Identity Consistency (RAIC)}}}

RAIC accounts for identity-bit instability under benign processing.
Following \(3\times3\) median filtering of a copy of \(Y\),
face detection, and alignment, a frozen MagFace model extracts
the identity feature \(u\in\mathbb{R}^{512}\).
The normalized feature \(f=u/\|u\|_2\) is projected by a fixed
matrix \(P_{96}\in\mathbb{R}^{96\times512}\), yielding
\(m=P_{96}f\), which is binarized at zero.

Given \(z=[f,|m|,\log\|u\|_2]\), an uncertainty head
\(g_{\theta}\) predicts the projection-error variances.
Under a zero-mean Gaussian approximation, the bit reliability
is estimated as
\begin{equation}
\begin{aligned}
v &= \operatorname{Softplus}(g_{\theta}(z))+\epsilon,\\
r_k &= \Pr(|E_k|<|m_k|)\\
    &= \operatorname{erf}\!\left(
       \frac{|m_k|}{\sqrt{2v_k}}
       \right), \quad k=1,\ldots,96,
\end{aligned}
\label{eq:raic_reliability}
\end{equation}
where \(E_k\sim\mathcal{N}(0,v_k)\) denotes the projection error,
\(g_{\theta}\) is a \(609\rightarrow256\rightarrow96\) MLP
with SiLU activation, and \(\epsilon=10^{-6}\).

RAIC downweights less reliable bits during identity comparison
while retaining all 96 bits and bounding the deviation from
the original Hamming distance.

\subsection{Training Strategy and Objectives}

We first train each watermarking branch independently
with its corresponding WPM branch.
The two watermarking branches are then jointly fine-tuned
under sequential embedding.
We subsequently freeze the encoders and decoders to
refine WPM. The RAIC uncertainty head is trained separately.

\subsubsection{\textbf{Watermark Communication Learning}}

For \(k\in\{R,W\}\), let \(m_k\) and \(M_k\) denote the
message and region mask of the current pathway.
The \(R\) pathway uses provenance message \(R\) and non-facial
mask \(M_b\), while the \(W\) pathway uses authentication
message \(W\) and facial mask \(M_f\).
The image symbols \(I_o\), \(I_c\), \(I_w\), and \(I_n\)
refer to the current pathway.

\par\smallskip
\noindent\hspace*{\parindent}\textbullet\enspace
\textit{Imperceptibility loss.}
We constrain the residual magnitude, perceptual distortion,
and frequency discrepancy:
\begin{equation}
\begin{aligned}
\mathcal{L}_{\mathrm{img}}^k
={}&\frac{1}{N_I}
\left\|G_k\odot(I_c-I_o)\right\|_2^2 \\
&+\lambda_{\mathrm{per}}\operatorname{LPIPS}(I_w,I_o)
+\lambda_{\mathrm{freq}}\operatorname{FFL}(I_w,I_o),
\end{aligned}
\label{eq:image_loss}
\end{equation}
where \(N_I\) counts image elements, including channels,
and \(G_k\) is the RGM gain map.
The first term penalizes the gain-modulated candidate residual
before region masking; LPIPS and FFL constrain the final
watermarked image.

\par\smallskip
\noindent\hspace*{\parindent}\textbullet\enspace
\textit{Watermark recovery loss.}
We apply a randomly sampled conventional distortion
\(\mathcal{T}\):
\begin{equation}
I_n=\mathcal{T}(I_w),
\label{eq:distortion}
\end{equation}
and supervise message recovery from the assigned region:
\begin{equation}
\mathcal{L}_{\mathrm{bit}}^k
=
\frac{1}{L_k}
\left\|D_k(I_n\odot M_k)-m_k\right\|_2^2,
\label{eq:bit_loss}
\end{equation}
where \(L_k\) is the message length.

\par\smallskip
\noindent\hspace*{\parindent}\textbullet\enspace
\textit{Watermark-presence loss.}
WPM receives the complete image and predicts a presence map
\(P_k(\cdot)\). Its target is \(M_k\) when the current
watermark is present and zero when absent:
\begin{equation}
\mathcal{L}_{\mathrm{pres}}^k
=
\frac{1}{2N_P}
\left[
\left\|P_k(I_n)-M_k\right\|_2^2
+
\left\|P_k(\mathcal{T}(I_o))\right\|_2^2
\right],
\label{eq:presence_loss}
\end{equation}
where \(N_P\) counts all presence-map pixels.
During independent training, both branches use
the original unwatermarked image \(I_o=X\) to
generate the absence sample \(\mathcal{T}(I_o)\).

\par\smallskip
\noindent\hspace*{\parindent}\textbullet\enspace
\textit{Total loss.}
The objective for independent training is
\begin{equation}
\begin{aligned}
\mathcal{L}_{\mathrm{stage1}}^k
={}&\mathcal{L}_{\mathrm{img}}^k
+\mathcal{L}_{\mathrm{stab}}^k\\
&+\lambda_d(t)\left(
\mathcal{L}_{\mathrm{bit}}^k
+\lambda_{\mathrm{pres}}\mathcal{L}_{\mathrm{pres}}^k
\right),
\end{aligned}
\label{eq:stage1_loss}
\end{equation}
where \(\lambda_{\mathrm{pres}}\) weights presence supervision,
and \(\lambda_d(t)\) gradually decreases the emphasis on
message recovery and presence prediction.

At \(256\times256\), \(\mathcal{L}_{\mathrm{stab}}^k\)
stabilizes the background hash through a margin loss
for \(R\) and preserves facial identity through cosine
distance and a projection margin loss for \(W\).
PCGrad~\cite{PCGrad} mitigates gradient conflicts
on the encoder and RGM.
At \(512\times512\), only the pixel, message recovery,
and watermark presence losses are jointly optimized
using a weighted sum.

\subsubsection{\textbf{Watermark Perception Refinement}}

Phase II freezes the encoders, RGM, and decoders, and trains
only WPM. At \(256\times256\), we use six watermark configurations:
\[
\mathcal{A}
=
\left\{
\mathrm{Clean},\;
R,\;
W,\;
R{+}W,\;
\mathrm{erase}\text{-}R,\;
\mathrm{erase}\text{-}W
\right\}.
\]
These cover no watermark, either watermark alone, both
watermarks, and local erasure of \(R\) or \(W\).

For image \(I^{(a)}\) under configuration \(a\), the target
\(Z_k^{(a)}\) is zero if watermark \(k\) is absent,
\(M_k\) if intact, or \(M_k\) with the erased area removed.
The main loss is
\begin{equation}
\mathcal{L}_{\mathrm{WPM}}
=
\frac{1}{|\mathcal{A}|}
\sum_{a\in\mathcal{A}}
\sum_{k\in\{R,W\}}
\operatorname{BCE}\!\left(
P_k(I^{(a)}),Z_k^{(a)}
\right).
\label{eq:wpe_loss}
\end{equation}
At \(512\times512\), we instead use sample-weighted BCE
on \(R\)-only images and clean/dual-watermarked pairs
with and without benign distortions.
Both resolutions use Dice loss and auxiliary supervision
for detail and boundary prediction.

\subsubsection{\textbf{Identity-Reliability Learning}}

With all other components frozen, we train the RAIC uncertainty
head \(g_{\theta}\) using clean images \(I_o^{(i)}\) and their
benignly distorted counterparts \(I_n^{(i)}\).
Let \(m_j(I)\) denote the \(j\)-th identity projection component.
The projection residual is
\begin{equation}
e_{i,j}
=
m_j\!\left(I_n^{(i)}\right)
-
m_j\!\left(I_o^{(i)}\right).
\label{eq:projection_residual}
\end{equation}
Under a zero-mean Gaussian error approximation, we minimize
\begin{equation}
\mathcal{L}_{\mathrm{unc}}
=
\frac{1}{2NK}
\sum_{i=1}^{N}\sum_{j=1}^{K}
\left[
\frac{e_{i,j}^{2}}{v_j(I_n^{(i)})}
+\log v_j(I_n^{(i)})
\right],
\label{eq:uncertainty_loss}
\end{equation}
where \(v_j\) is the predicted variance under this approximation,
\(N\) is the number of image pairs, and \(K=96\).
No face-swapping samples are used.
Clean references provide training supervision only; at
verification, the head uses the input alone, without
watermark-derived identity references.

\subsection{\textbf{\textit{Blind Hierarchical Verification}}}

GateMark verifies an input image \(Y\) without access to the
original image or watermark messages. FaceSegNet predicts the
facial mask \(\widehat{M}_W\) and its non-facial complement
\(\widehat{M}_R\). The regional decoders recover
\(\widehat{W}\) and \(\widehat{R}\), while WPM-R and WPM-W
process the complete image to produce \(P_R\) and \(P_W\).
These signals support protection status,
watermark-evidence integrity assessment, and RAIC-based
identity comparison in sequence.

\subsubsection{\textbf{Protection Status}}

GateMark assesses protection status by combining provenance
message verification with spatial watermark evidence.
We recompute the background hash
\(h_{\mathrm{bg}}=H_{\mathrm{bg}}^{30}(Y,\widehat{M}_R)\),
excluding the two auxiliary filename bits.
Let \(p_i\) denote the continuous estimate of the \(i\)-th
content bit and \(h_i\) its recomputed counterpart.
The message score combines hard agreement, decoding confidence,
and soft agreement:
\begin{equation}
Q_R=\frac{1}{30}\sum_{i=1}^{30}
\frac{2s_i+c_i+3a_i}{6},
\label{eq:hash_score}
\end{equation}
where \(s_i=\mathbf{1}[\mathbf{1}[p_i\geq0.5]=h_i]\),
\(c_i=2|p_i-0.5|\), and
\(a_i=h_ip_i+(1-h_i)(1-p_i)\).
The continuous estimates are clipped to \([0,1]\)
at \(256\times256\).

For spatial verification, let \(\Omega_R\) denote the
predicted non-facial region. We combine the mean response
strength of \(P_R\) with its coverage above \(0.5\):
\begin{equation}
Q_{\mathrm{WPM}}
=
\frac{1}{|\Omega_R|}
\sum_{u\in\Omega_R}
\left[
\alpha P_R(u)
+(1-\alpha)\mathbf{1}[P_R(u)>0.5]
\right],
\label{eq:wpe_score}
\end{equation}
where \(\alpha=0.2\).
The protection status score is
\begin{equation}
Q_1=\lambda Q_R+(1-\lambda)Q_{\mathrm{WPM}},
\label{eq:protection_score}
\end{equation}
where \(\lambda=0.9\).
If \(Q_1<\tau_Q\), GateMark returns
\textsc{Unverifiable}; otherwise, verification continues.
This stage assesses protection status, not authenticity.

\subsubsection{\textbf{Watermark-Evidence Integrity}}

The first 32 bits of the facial message replicate \(R\).
We assess this association using both the decoded provenance
message and a content-reconstructed candidate:
\begin{equation}
R_1=\widehat{R},
\qquad
R_2=R_{\mathrm{bg}}
=\widehat{R}_{1:2}\parallel h_{\mathrm{bg}}.
\label{eq:provenance_candidates}
\end{equation}
The second candidate retains the auxiliary tag and replaces
the decoded content bits with the recomputed background hash.
Message integrity is measured by
\begin{equation}
Q_{\mathrm{msg}}
=
1-\frac{1}{32}
\min_{j\in\{1,2\}}
d_H(\widehat{W}_{1:32},R_j).
\label{eq:message_integrity}
\end{equation}

We also assess spatial complementarity.
Since the two watermarks occupy complementary regions,
\(P_W\) is expected to overlap with \(1-P_R\).
Their agreement is measured by Soft Dice:
\begin{equation}
Q_{\mathrm{spa}}
=
\frac{
2\sum_u P_W(u)\bigl(1-P_R(u)\bigr)
}{
\sum_u P_W(u)+\sum_u\bigl(1-P_R(u)\bigr)
},
\label{eq:spatial_integrity}
\end{equation}
where the sums cover all image locations.

GateMark returns \textsc{Evidence-damaged} only when both
\(Q_{\mathrm{msg}}\leq\tau_{\mathrm{msg}}\) and
\(Q_{\mathrm{spa}}\leq\tau_{\mathrm{spa}}\);
otherwise, the input proceeds to identity verification.
This result indicates abnormal watermark evidence without
attributing its cause to face swapping.

\subsubsection{\textbf{Identity Consistency}}

For queries that pass the preceding checks, RAIC compares
the current identity code with watermark-derived references.
If a valid facial identity cannot be extracted, GateMark
returns \textsc{Unverifiable}.
Otherwise, let \(b=B_{96}(Y)\) denote the current identity code.
With \(R_3=\widehat{W}_{1:32}\), the three reference
codes are recovered as
\begin{equation}
\widehat{B}_j
=
\widehat{W}_{33:128}\oplus C_{96}(R_j),
\quad j\in\{1,2,3\},
\label{eq:identity_reference}
\end{equation}
where \(C_{96}\) is the fixed BCH-derived check sequence
defined in the payload construction.

Using the bit-reliability scores \(r_k\) from
Eq.~\eqref{eq:raic_reliability}, RAIC assigns
\begin{equation}
w_k
=
\lambda_{\mathrm{id}}
+(1-\lambda_{\mathrm{id}})r_k,
\label{eq:identity_weights}
\end{equation}
where \(0<\lambda_{\mathrm{id}}\leq1\) provides a nonzero
weight floor, keeping all 96 bits involved.
Let \(e_{j,k}=\mathbf{1}[b_k\neq\widehat{B}_{j,k}]\).
The ordinary and reliability-weighted distances are
\begin{equation}
H_j=\sum_{k=1}^{96}e_{j,k},
\qquad
\widetilde{H}_j
=
96\frac{\sum_{k=1}^{96}w_ke_{j,k}}
{\sum_{k=1}^{96}w_k}.
\label{eq:identity_hamming}
\end{equation}
The normalization retains the original \(0\)--\(96\)
distance scale. To limit departures from ordinary Hamming
comparison, we bound the adjustment for each candidate:
\begin{equation}
D_j
=
H_j+\operatorname{clip}\!\left(
\widetilde{H}_j-H_j,-\Delta,\Delta
\right),
\quad
D_{\mathrm{id}}=\min_{j\in\{1,2,3\}}D_j.
\label{eq:identity_distance}
\end{equation}
Thus, each candidate distance changes by at most \(\Delta\)
before the minimum is selected.
Setting \(\lambda_{\mathrm{id}}=1\) or \(\Delta=0\)
recovers the ordinary Hamming-distance criterion.

If \(D_{\mathrm{id}}\geq\tau_d\), GateMark returns
\textsc{Identity-mismatched}; otherwise, it returns
\textsc{No anomaly detected}.

\section{EXPERIMENTS}
\label{sec:experiments}
\subsection{Implementation Details}
\textbf{Datasets.}
We use CelebA-HQ~\cite{celeb1} as the primary dataset for training,
validation, and in-domain evaluation, following the official CelebA
partition mapped to CelebA-HQ.
It contains 30,000 high-quality facial images from 6,217 identities.
To assess cross-dataset generalization, we further evaluate GateMark on
FFHQ~\cite{FFHQ}, which is excluded from model training, validation, and
threshold selection.
All images are resized to \(256\times256\) and \(512\times512\)
for the two experimental settings, respectively.

\textbf{Manipulation Pools.}
To simulate common image degradations and evaluate generalization to unseen
face-swapping models, we evaluate GateMark using a Common Pool and a
Malicious Pool. The Common Pool contains eight degradation conditions:
real JPEG compression, resizing, Gaussian blur, median blur, dropout,
salt-and-pepper noise, Gaussian noise, and hue shift.
The Malicious Pool includes 11 face-swapping models:
CSCS~\cite{cscs}, HiFiFace~\cite{hififace}, RAFSwap~\cite{RAFSwap},
InfoSwap~\cite{infoswap}, E4S~\cite{e4s}, CanonSwap~\cite{canonswap},
FaceAdapter~\cite{FaceAdapter}, DiffSwap~\cite{zhao2023diffswap},
BlendFace~\cite{BlendFace}, MobileFaceSwap~\cite{mobilefaceswap},
and AFS~\cite{AFS}.

\begin{figure*}[t]
\centering
\includegraphics[width=\textwidth]{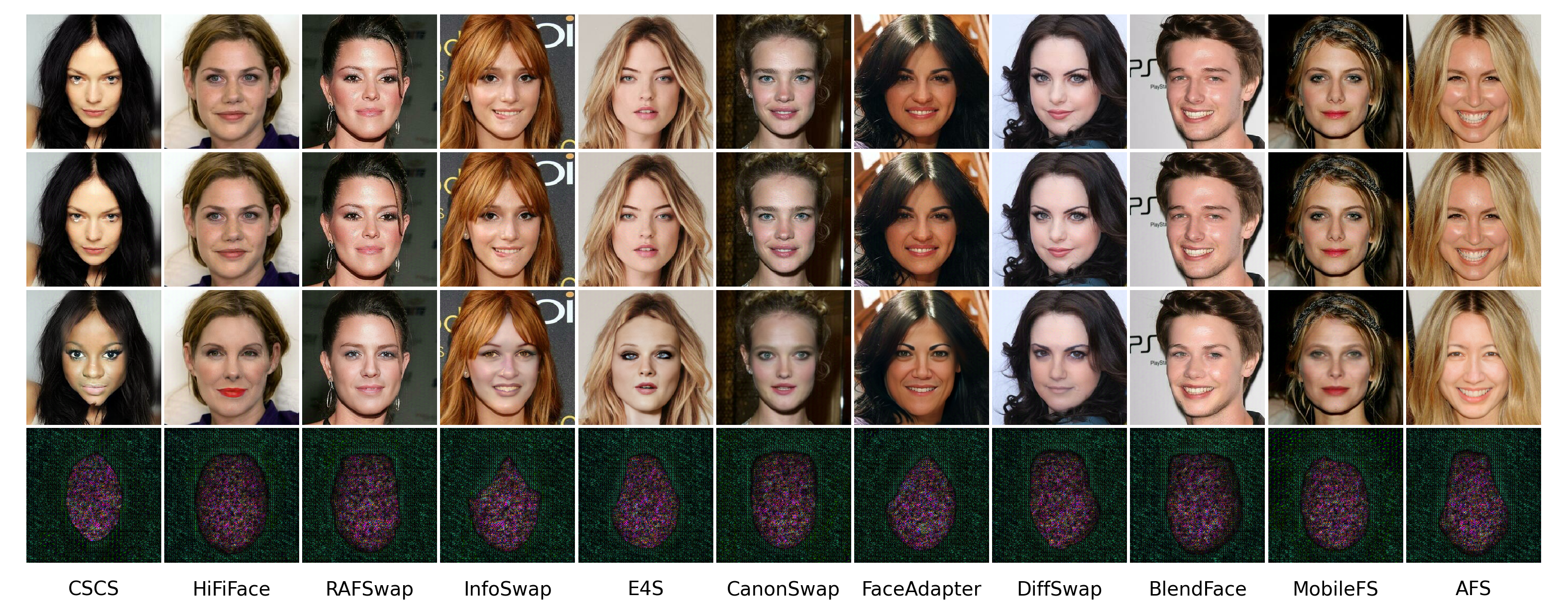}
\caption{Qualitative results for 11 face-swapping methods. Each column shows,
from top to bottom, the original image \(I_o\), the watermarked image \(I_w\),
the face-swapped image \(I_n\), and the \(20\times\)-amplified embedding
residual \(\lvert I_w-I_o\rvert\). All images are shown at
\(256\times256\), with the face-swapping method names displayed below the
corresponding columns.}
\label{fig:gatemark_qualitative}
\end{figure*}

\begin{table}[!t]
\centering
\footnotesize
\renewcommand{\arraystretch}{1.2}
\setlength{\tabcolsep}{3pt}
\caption{Evaluation of Watermarked Image Quality on CelebA-HQ Using PSNR and SSIM Across Different Models, Image Resolutions, and Message Lengths}
\label{tab:1}
\tiny
\setlength{\tabcolsep}{5pt}
\renewcommand{\arraystretch}{1.2}
\resizebox{\columnwidth}{!}{%
\begin{tabular}{@{}lcccc@{}}
\toprule
Model & \makecell{Image\\Size} & \makecell{Message\\Length} & PSNR  $\uparrow$ & SSIM  $\uparrow$\\ \midrule
SepMark\cite{sepmark}        & $256 \times 256$ & 128  & 38.3302         & 0.9659                   \\
LampMark\cite{lampmark}        & $256 \times 256$ & 128  & 39.7552         & 0.9639                  \\
WavMark\cite{wavelet}        & $256 \times 256$ & 128  & 40.3687         & 0.9782                  \\
SegFaceMark\cite{segfacemark}        & $256 \times 256$ & 128  & 39.6025         & 0.9871                 \\
LIDMark\cite{all}        & $256 \times 256$ & 152  & 44.6421         & 0.9939                  \\
FractalForensics\cite{fractalforensics} & $256 \times 256$ & 256  & 34.1032 & 0.9450 \\
\textbf{Ours}  & $256 \times 256$ & 160  & 41.2929 & 0.9809   \\ \midrule
FractalForensics\cite{fractalforensics}      & $512 \times 512$ & 1024 & 39.1002         & 0.9658                  \\
\textbf{Ours}  & $512 \times 512$ & 160 & 41.6652 & 0.9911  \\ \bottomrule
\end{tabular}%
}
\end{table}

\begin{table}[!t]
\centering
\caption{Spatial localization of the \(R\)- and \(W\)-watermark probability
maps on CelebA-HQ. IoU is evaluated on watermarked images, whereas clean FPR
denotes the percentage of falsely activated pixels in the corresponding
original images.}
\label{tab:pid_localization}
\footnotesize
\setlength{\tabcolsep}{3.5pt}
\renewcommand{\arraystretch}{1.15}

\begin{tabular*}{\columnwidth}
{@{\extracolsep{\fill}}lcccc@{}}
\toprule
& \multicolumn{2}{c}{Watermarked images}
& \multicolumn{2}{c}{Clean images} \\
\cmidrule(lr){2-3}
\cmidrule(lr){4-5}

Resolution
& \(\mathrm{IoU}_{R}\uparrow\)
& \(\mathrm{IoU}_{W}\uparrow\)
& \(\mathrm{FPR}_{R}\downarrow\)
& \(\mathrm{FPR}_{W}\downarrow\) \\
\midrule

\(256\times256\)
& 0.9764
& 0.9669
& 0.4998\%
& 1.1056\% \\

\(512\times512\)
& 0.9949
& 0.9890
& 0.0000\%
& 0.0000\% \\

\bottomrule
\end{tabular*}
\end{table}

\textbf{Parameters.}
The proposed method is implemented in PyTorch and trained on a single NVIDIA
Quadro RTX 6000 GPU with 24\,GB memory. Experiments are conducted at
\(256\times256\) and \(512\times512\) resolutions, both using a 32-bit
provenance message \(R\) and a 128-bit facial authentication message \(W\).
In the first stage, the two watermark encoder--decoder paths are trained
separately using AdamW with an effective batch size of 16, an initial learning
rate of \(1\times10^{-4}\), and cosine learning-rate decay. In the second stage, the learning rates for WPM-R and WPM-W
are both \(3\times10^{-5}\) at \(256\times256\), and
\(3\times10^{-6}\) and \(10^{-5}\), respectively,
at \(512\times512\).

\textbf{Baseline.}
To comprehensively evaluate the proposed model under practical conditions, six watermark-based proactive forensic methods are selected for comparison: SepMark\cite{sepmark}, LampMark\cite{lampmark}, WavMark\cite{wavelet}, SegFaceMark\cite{segfacemark}, LIDMark\cite{all}, and FractalForensics\cite{fractalforensics}. Two passive detectors, Effort\cite{Effort} and DFD-HR\cite{DFD-HR}, are additionally included in the forgery-detection experiments. All baselines are evaluated using publicly available implementations and pretrained weights, following their original experimental settings whenever possible. The comparisons are conducted primarily at a resolution of \(256\times256\). At \(512\times512\), FractalForensics is the only baseline for which directly comparable results are available.

\begin{table}[!t]
\centering
\caption{Gate~I protection-status verification at
\(256\times256\) (top) and \(512\times512\) (bottom).
Pass rate denotes the percentage of images satisfying
\(Q_1\geq\tau_Q\), with \(\tau_Q=0.62\) for all image
sources and both resolutions.}
\label{tab:qualification}
\footnotesize
\setlength{\tabcolsep}{3pt}
\renewcommand{\arraystretch}{1.12}

\begin{tabular*}{\columnwidth}
{@{\extracolsep{\fill}}llcrr@{}}
\toprule
Image source
& Venue
& Input type
& Mean \(Q_1\)
& Pass rate (\%) \\
\midrule

SepMark~\cite{sepmark}
& MM'23
& Foreign
& 0.4334
& 0.00 \\

LampMark~\cite{lampmark}
& MM'24
& Foreign
& 0.4336
& 0.00 \\

FractalForensics~\cite{fractalforensics}
& MM'25
& Foreign
& 0.4339
& 0.00 \\

WavMark~\cite{wavelet}
& IP\&M'26
& Foreign
& 0.4327
& 0.00 \\

SegFaceMark~\cite{segfacemark}
& TCSVT'26
& Foreign
& 0.4327
& 0.00 \\

LIDMark~\cite{all}
& CVPR'26
& Foreign
& 0.4347
& 0.00 \\

Clean images
& --
& Clean
& 0.4339
& 0.00 \\

\textbf{GateMark (ours)}
& --
& GateMark
& 0.9854
& 99.99 \\

\midrule

FractalForensics~\cite{fractalforensics}
& MM'25
& Foreign
& 0.4511
& 0.00 \\

Clean images
& --
& Clean
& 0.4491
& 0.00 \\

\textbf{GateMark (ours)}
& --
& GateMark
& 0.9891
& 99.99 \\

\bottomrule
\end{tabular*}
\end{table}

\subsection{Imperceptibility}
Watermark protection should preserve the visual fidelity of facial images.
We first evaluate embedding distortion using peak signal-to-noise ratio
(PSNR) and structural similarity index (SSIM). PSNR quantifies pixel-level
fidelity, whereas SSIM measures the preservation of structural information.
Higher values of both metrics indicate better image quality.
As shown in Table~\ref{tab:1}, GateMark jointly embeds the 32-bit provenance
message \(R\) and the 128-bit facial authentication message \(W\) at
\(256\times256\), achieving a PSNR of 41.2929~dB and an SSIM of 0.9809. At
\(512\times512\), the two metrics reach 41.6652~dB and 0.9911, respectively.
Because the evaluated methods use different image resolutions and message
lengths, the results should not be interpreted as a strict ranking under an
identical embedding capacity. Nevertheless, GateMark maintains high PSNR and
SSIM values under both configurations, indicating that the protected images
retain good visual quality and structural integrity. In addition, as shown in Fig.~\ref{fig:gatemark_qualitative}, the watermarked
images are visually consistent with the original images and exhibit no
noticeable distortion.

\newcommand{\zeroBER}{0.0000\%}
\newcommand{\zerorow}[1]{%
#1
& \zeroBER & \zeroBER & \zeroBER & \zeroBER
& \zeroBER & \zeroBER & \zeroBER & \zeroBER
& \zeroBER & \zeroBER & \zeroBER \\}

\newcommand{\basehead}[2]{%
\shortstack[c]{\strut #1\\[-1pt]{\scriptsize\strut #2}}}

\newcommand{\ourshead}[1]{%
\shortstack[c]{\strut\textbf{GateMark}\\[-1pt]\textit{\strut #1}}}

\begin{table*}[t]
\centering
\footnotesize
\renewcommand{\arraystretch}{1.08}
\setlength{\tabcolsep}{2.6pt}
\caption{Watermark recovery bit error rates under benign image operations and face-swapping manipulations. GateMark separately reports the BERs of its 32-bit provenance message $R$ and 128-bit facial authentication message $W$. At $512\times512$, FractalForensics is the only baseline included in the comparison.}
\label{tab:robustness_ber}

\begin{adjustbox}{max width=\textwidth}
\begin{tabular}{l*{11}{c}}
\toprule
& \multicolumn{8}{c}{\textbf{\(256\times256\)}}
& \multicolumn{3}{c}{\textbf{\(512\times512\)}} \\
\cmidrule(lr){2-9}
\cmidrule(l){10-12}

\basehead{\textbf{Manipulation}}{}
& \basehead{SepMark}{\cite{sepmark}}
& \basehead{LampMark}{\cite{lampmark}}
& \basehead{WavMark}{\cite{wavelet}}
& \basehead{SegFaceMark}{\cite{segfacemark}}
& \basehead{LIDMark}{\cite{all}}
& \basehead{FractalForensics}{\cite{fractalforensics}}
& \ourshead{\(R\)}
& \ourshead{\(W\)}
& \basehead{FractalForensics}{\cite{fractalforensics}}
& \ourshead{\(R\)}
& \ourshead{\(W\)} \\
\midrule

JPEG (Q=50)
& 0.0547\% & 0.1237\% & 0.5719\% & 0.0648\%
& 0.2625\% & 0.1719\% & 0.3063\% & 0.7094\%
& 0.0834\% & 0.2938\% & 0.0922\% \\

Resize (0.5)
& 0.0063\% & 0.0830\% & 0.0000\% & 0.0000\%
& 0.0000\% & 0.5062\% & 0.0000\% & 0.0000\%
& 0.0387\% & 0.0063\% & 0.0016\% \\

GaussianBlur
& 0.0000\% & 0.0877\% & 0.0000\% & 0.0000\%
& 0.0000\% & 0.1117\% & 0.0000\% & 0.0000\%
& 0.0061\% & 0.0000\% & 0.0000\% \\

MedianBlur
& 0.0406\% & 0.0986\% & 0.0328\% & 0.0000\%
& 0.0000\% & 3.1484\% & 0.0000\% & 0.0063\%
& 0.0789\% & 0.0125\% & 0.0047\% \\

Dropout (0.5)
& 0.6063\% & 0.1926\% & 0.0266\% & 0.0063\%
& 0.0125\% & 1.6187\% & 0.0000\% & 0.0000\%
& 1.2162\% & 0.0000\% & 0.0016\% \\

SaltPepper (0.1)
& 3.8516\% & 10.7508\% & 0.2891\% & 3.7813\%
& 36.6125\% & 28.7055\% & 0.0000\% & 0.1203\%
& 33.8176\% & 0.0000\% & 0.0000\% \\

GaussianNoise (0.1)
& 0.0516\% & 0.1206\% & 0.7188\% & 0.0079\%
& 5.8750\% & 0.5594\% & 0.0000\% & 0.0063\%
& 0.5295\% & 0.1812\% & 0.1641\% \\

Hue Shift (0.05)
& 0.0000\% & 0.1125\% & 0.0000\% & 0.0063\%
& 0.0000\% & 0.0055\% & 0.0000\% & 0.0000\%
& 0.0008\% & 0.0000\% & 0.0000\% \\
\midrule

Average
& 0.5764\% & 1.4462\% & 0.2049\% & 0.4833\%
& 5.3453\% & 4.3534\% & 0.0383\% & 0.1053\%
& 4.4714\% & 0.0617\% & 0.0330\% \\

\midrule
CSCS~\cite{cscs}
& 1.2828\% & 0.0939\% & 0.0047\% & 0.0191\%
& 0.0563\% & 5.7406\% & 0.0563\% & 0.0406\%
& 12.9227\% & 0.1000\% & 18.5328\% \\

HiFiFace~\cite{hififace}
& 2.3172\% & 2.3391\% & 0.0063\% & 0.0225\%
& 0.1250\% & 9.5844\% & 0.0000\% & 42.8250\%
& 11.9266\% & 0.0063\% & 44.7375\% \\

RAFSwap~\cite{RAFSwap}
& 0.3250\% & 0.4516\% & 0.0063\% & 0.0064\%
& 0.1500\% & 6.0000\% & 0.0000\% & 0.3109\%
& 10.7631\% & 0.0250\% & 15.0094\% \\

InfoSwap~\cite{infoswap}
& 0.8969\% & 0.1938\% & 0.0125\% & 0.0098\%
& 0.0250\% & 11.0781\% & 0.0000\% & 11.0422\%
& 13.7588\% & 0.0000\% & 42.9312\% \\

E4S~\cite{e4s}
& 6.4906\% & 5.2844\% & 0.0547\% & 1.2004\%
& 2.0625\% & 13.8594\% & 0.0000\% & 50.0250\%
& 16.3035\% & 0.0375\% & 50.1500\% \\

CanonSwap~\cite{canonswap}
& 1.5891\% & 0.5734\% & 0.0234\% & 0.9830\%
& 0.1500\% & 8.5664\% & 0.0000\% & 44.7641\%
& 11.6734\% & 0.6250\% & 48.6172\% \\

FaceAdapter~\cite{FaceAdapter}
& 6.8832\% & 9.6344\% & 0.5565\% & 0.0000\%
& 8.2237\% & 18.9198\% & 0.0000\% & 49.9433\%
& 21.4863\% & 0.3106\% & 49.8162\% \\

DiffSwap~\cite{zhao2023diffswap}
& 0.0364\% & 0.9464\% & 0.0032\% & 2.3315\%
& 0.2151\% & 5.7363\% & 0.0000\% & 8.8600\%
& 7.7430\% & 0.0000\% & 20.7621\% \\

BlendFace~\cite{BlendFace}
& 0.1703\% & 0.1221\% & 0.0016\% & 0.1012\%
& 0.0000\% & 3.1570\% & 0.0000\% & 0.0344\%
& 4.6248\% & 0.0000\% & 1.3422\% \\

MobileFaceSwap~\cite{mobilefaceswap}
& 0.0125\% & 0.0877\% & 0.0000\% & 0.2514\%
& 0.0000\% & 1.9681\% & 0.0000\% & 0.0000\%
& 5.3582\% & 0.0063\% & 0.5953\% \\

AFS~\cite{AFS}
& 2.8000\% & 2.6365\% & 0.0063\% & 3.2515\%
& 0.3125\% & 9.7984\% & 0.0000\% & 44.4484\%
& 11.9084\% & 0.0000\% & 45.2188\% \\
\midrule

Average
& 2.0731\% & 2.0330\% & 0.0614\%
& 0.7433\% & 1.0291\% & 8.5826\%
& 0.0051\% & 22.9358\% & 11.6790\%
& 0.1010\% & 30.7012\% \\
\bottomrule
\end{tabular}
\end{adjustbox}
\end{table*}

\begin{figure*}[t]
\centering
\includegraphics[width=\textwidth]
{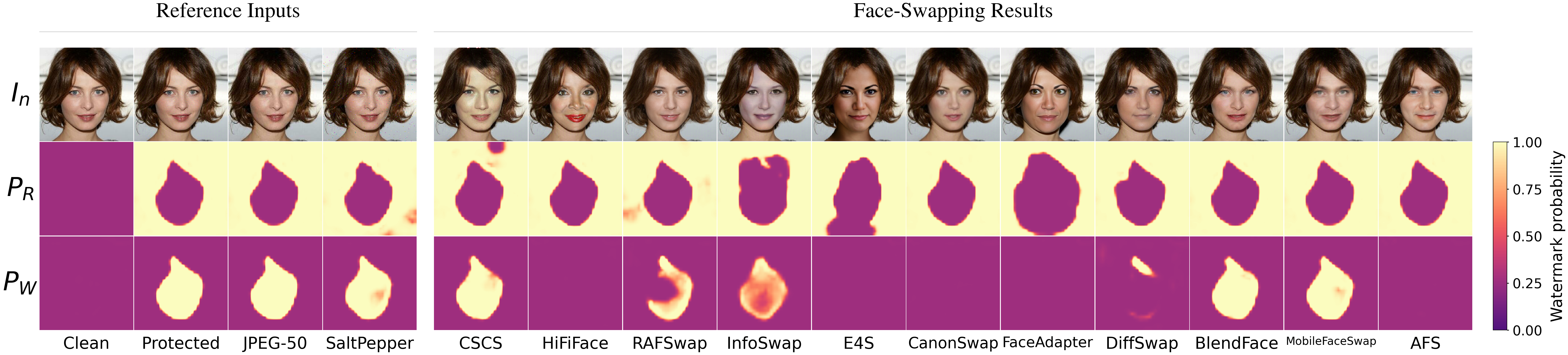}
\caption{Qualitative results of dual-region watermark perception.
Rows show the input images $I_n$ and watermark presence maps
$P_R$ and $P_W$, from top to bottom. Reference inputs include
Clean, Protected, JPEG-50, and SaltPepper; the remaining columns
show results from 11 face-swapping methods. Brighter colors
indicate higher predicted watermark presence probabilities.}
\label{fig:wpe_maps}
\end{figure*}

\newcommand{\dethead}[2]{%
\shortstack[c]{\strut #1\\[-1pt]{\scriptsize\strut #2}}}

\newcommand{\gatemarkhead}{%
\shortstack[c]{\strut\textbf{GateMark}\\[-1pt]
{\scriptsize\strut Ours}}}

\begin{table*}[t]
\centering
\footnotesize
\renewcommand{\arraystretch}{1.10}
\setlength{\tabcolsep}{2.4pt}
\caption{Face-swapping detection performance in terms of AUC
(\%, higher is better) on CelebA-HQ. All methods are evaluated at
\(256\times256\), while FractalForensics and GateMark are additionally
evaluated at \(512\times512\). The {\upshape\itshape Mixed} row reports the AUC
computed by pooling samples from all 11 face-swapping methods
against the corresponding benign sample pool.}
\label{tab:face_swap_detection}

\begin{adjustbox}{max width=\textwidth}
\begin{tabular}{
l
*{6}{c}
@{\hspace{5pt}}
*{2}{c}
@{\hspace{5pt}}
*{2}{c}
}
\toprule
& \multicolumn{8}{c}{\textbf{\(256\times256\)}}
& \multicolumn{2}{c}{\textbf{\(512\times512\)}} \\
\cmidrule(lr){2-9}
\cmidrule(l){10-11}

& \multicolumn{6}{c}{\textit{Proactive Methods}}
& \multicolumn{2}{c}{\textit{Passive Detectors}}
& \multicolumn{2}{c}{\textit{Proactive Methods}} \\
\cmidrule(lr){2-7}
\cmidrule(lr){8-9}
\cmidrule(l){10-11}

\dethead{\textbf{Manipulation}}{}
& \dethead{SepMark}{\cite{sepmark}}
& \dethead{WavMark}{\cite{wavelet}}
& \dethead{SegFaceMark}{\cite{segfacemark}}
& \dethead{LIDMark}{\cite{all}}
& \dethead{FractalForensics}{\cite{fractalforensics}}
& \gatemarkhead
& \dethead{Effort}{\cite{Effort}}
& \dethead{DFD-HR}{\cite{DFD-HR}}
& \dethead{FractalForensics}{\cite{fractalforensics}}
& \gatemarkhead \\
\midrule

CSCS~\cite{cscs}
& 71.51\% & 51.87\%
& 98.03\% & 92.72\%
& 85.01\% & 99.74\%
& 97.29\% & 96.50\% & 88.77\% & 99.73\% \\

HiFiFace~\cite{hififace}
& 69.21\% & 65.51\%
& 97.99\% & 89.41\%
& 88.00\% & 99.84\%
& 98.81\% & 99.78\% & 88.84\% & 99.78\% \\

RAFSwap~\cite{RAFSwap}
& 47.72\% & 43.79\%
& 98.52\% & 88.66\%
& 86.06\% & 99.69\%
& 99.12\% & 99.95\% & 88.83\% & 99.91\% \\

InfoSwap~\cite{infoswap}
& 44.89\% & 81.65\%
& 97.32\% & 93.41\%
& 88.49\% & 99.80\%
& 99.13\% & 99.96\% & 88.84\% & 99.98\% \\

E4S~\cite{e4s}
& 39.03\% & 89.38\% & 90.70\% & 85.19\% & 88.82\% & 99.83\%
& 98.86\% & 99.87\% & 88.89\% & 99.60\% \\

CanonSwap~\cite{canonswap}
& 40.96\% & 98.41\% & 88.17\% & 87.62\% & 87.95\% & 99.85\%
& 98.90\% & 99.66\% & 88.89\% & 99.40\% \\

FaceAdapter~\cite{FaceAdapter}
& 51.45\% & 98.97\% & 89.32\% & 85.91\% & 88.98\% & 99.86\%
& 93.95\% & 96.18\% & 88.89\% & 99.39\% \\

DiffSwap~\cite{zhao2023diffswap}
& 51.07\% & 56.95\% & 91.45\% & 90.74\% & 85.79\% & 99.55\%
& 99.26\% & 99.97\% & 88.89\% & 99.81\% \\

BlendFace~\cite{BlendFace}
& 62.94\% & 41.25\% & 90.74\% & 91.17\% & 79.09\% & 99.64\%
& 89.42\% & 82.86\% & 88.85\% & 99.92\% \\

MobileFaceSwap~\cite{mobilefaceswap}
& 79.94\% & 37.81\% & 87.19\% & 90.65\% & 70.54\% & 97.16\%
& 98.39\% & 99.24\% & 87.61\% & 98.05\% \\

AFS~\cite{AFS}
& 52.71\% & 69.93\% & 86.65\% & 85.64\% & 88.12\% & 99.84\%
& 98.58\% & 99.94\% & 88.76\% & 99.79\% \\

\midrule
\textbf{Mixed}
& 55.58\% & 66.87\% & 92.37\% & 89.19\% & 85.17\% & 99.53\%
& 97.42\% & 97.62\% & 88.73\% & 99.58\% \\
\bottomrule
\end{tabular}
\end{adjustbox}
\end{table*}

\subsection{Gate I: Protection Eligibility Verification}

Reliable watermark perception requires the predicted spatial responses to
remain consistent with the designated embedding regions. We therefore examine
the probability maps \(P_R\) and \(P_W\) produced by WPM-R and WPM-W, using
IoU to measure their spatial overlap with the corresponding embedding regions
and clean FPR to quantify falsely activated pixels in the original images.
As shown in Table~\ref{tab:pid_localization}, all IoU values exceed 0.96 at
both resolutions, while false activations remain limited and decrease to zero
at \(512\times512\). These results show that the two WPM modules accurately
identify their respective watermark regions while suppressing unrelated
responses.
Building on these reliable spatial responses, we further evaluate whether
Gate~I can distinguish GateMark-protected images from unsupported inputs.
Images produced by other watermarking methods are treated as foreign
watermarked inputs, while clean images provide an additional negative
reference. The status threshold is determined on the validation set
and remains fixed during testing.

As shown in Table~\ref{tab:qualification}, GateMark achieves mean
qualification scores of \(0.9854\) and \(0.9891\) at \(256\times256\) and
\(512\times512\), respectively, with a \(99.99\%\) pass rate at both
resolutions. In contrast, all foreign watermarked and clean images remain
below the threshold, resulting in zero pass rates. This clear separation
shows that Gate~I reliably identifies protection evidence specific to
GateMark and prevents unsupported inputs from entering the subsequent
verification stages.

\begin{table}[t]
\centering
\footnotesize
\renewcommand{\arraystretch}{1.15}
\setlength{\tabcolsep}{2.3pt}
\caption{Cross-dataset evaluation of GateMark at $256\times256$
(upper rows) and $512\times512$ (lower rows). Gate I reports
mean $R/W$ IoU and protected-image pass rate; AUC uses pooled scores.}
\label{tab:cross_dataset}

\begin{adjustbox}{max width=\columnwidth}
\begin{tabular}{@{}lcccccc@{}}
\toprule
\multirow{2}{*}{\textbf{Dataset}}
& \multicolumn{2}{c}{\textbf{Imperceptibility}}
& \textbf{Gate I}
& \multicolumn{2}{c}{\textbf{Mean BER (\%)}}
& \textbf{Detection} \\
\cmidrule(lr){2-3}
\cmidrule(lr){4-4}
\cmidrule(lr){5-6}
\cmidrule(l){7-7}
& PSNR $\uparrow$
& SSIM $\uparrow$
& \shortstack{mIoU / Pass\\(\%)}
& \shortstack{Common\\$R/W$}
& \shortstack{Deepfake\\$R/W$}
& AUC (\%) $\uparrow$ \\
\midrule

\multirow{2}{*}{CelebA-HQ}
& 41.2929 & 0.9809 & 97.17 / 99.99
& 0.0383 / 0.1053 & 0.0051 / 22.9358 & 99.53 \\
& 41.6652 & 0.9911 & 99.20/ 99.99
& 0.0617 / 0.0330 & 0.1010 / 30.7012 & 99.58 \\
\midrule

\multirow{2}{*}{FFHQ}
& 41.0802 & 0.9704 & 95.94 / 99.99
& 0.1727 / 0.1676 & 0.0000 / 23.3767 & 99.36 \\
& 40.6248 & 0.9738 & 96.00 / 99.99
& 0.2250 / 0.1465 & 0.5426 / 33.0823 & 99.53 \\
\bottomrule
\end{tabular}
\end{adjustbox}
\end{table}

\subsection{Gate II: Watermark-Evidence Integrity}

For images that pass protection verification, Gate II assesses the integrity of the watermark evidence. The non-facial message \(R\) serves as a
stable provenance reference, whereas the recovery of the facial message
\(W\) reflects watermark integrity in the face region. GateMark identifies
abnormal evidence using the message-consistency score \(Q_{\mathrm{msg}}\)
and the spatial-complementarity score \(Q_{\mathrm{spa}}\); the remaining
queries proceed to Gate~III for identity-consistency verification.

Message recovery is evaluated using the bit error rate (BER). For branch
\(k\in\{R,W\}\), it is defined as
\begin{equation}
\operatorname{BER}_{k}
=
\frac{1}{L_k}
\sum_{i=1}^{L_k}
\mathbf{1}\!\left[
\phi\!\left(\widehat{m}_{k,i}\right)\neq m_{k,i}
\right]\times100\%,
\label{eq:ber}
\end{equation}
where \(m_k\) and \(\widehat{m}_k\) denote the embedded and recovered
messages, \(L_R=32\), \(L_W=128\), and
\(\phi(z)=\mathbf{1}[z\geq0.5]\). The embedded messages are used only to
compute BER and are not required during blind verification.
As shown in Table~\ref{tab:robustness_ber}, the average BERs of both messages
remain below \(1\%\) at the two resolutions under all eight benign
operations, demonstrating robustness to common image processing. Under face
swapping, the average BER of \(R\) remains below \(0.11\%\), whereas that of
\(W\) reaches \(22.94\%\) and \(30.70\%\) at \(256\times256\) and
\(512\times512\), respectively. The provenance message in the non-facial
region therefore remains stable, while most face-swapping methods disrupt the
facial watermark.

\begin{figure}[!t]
\centering
\includegraphics[width=\columnwidth]{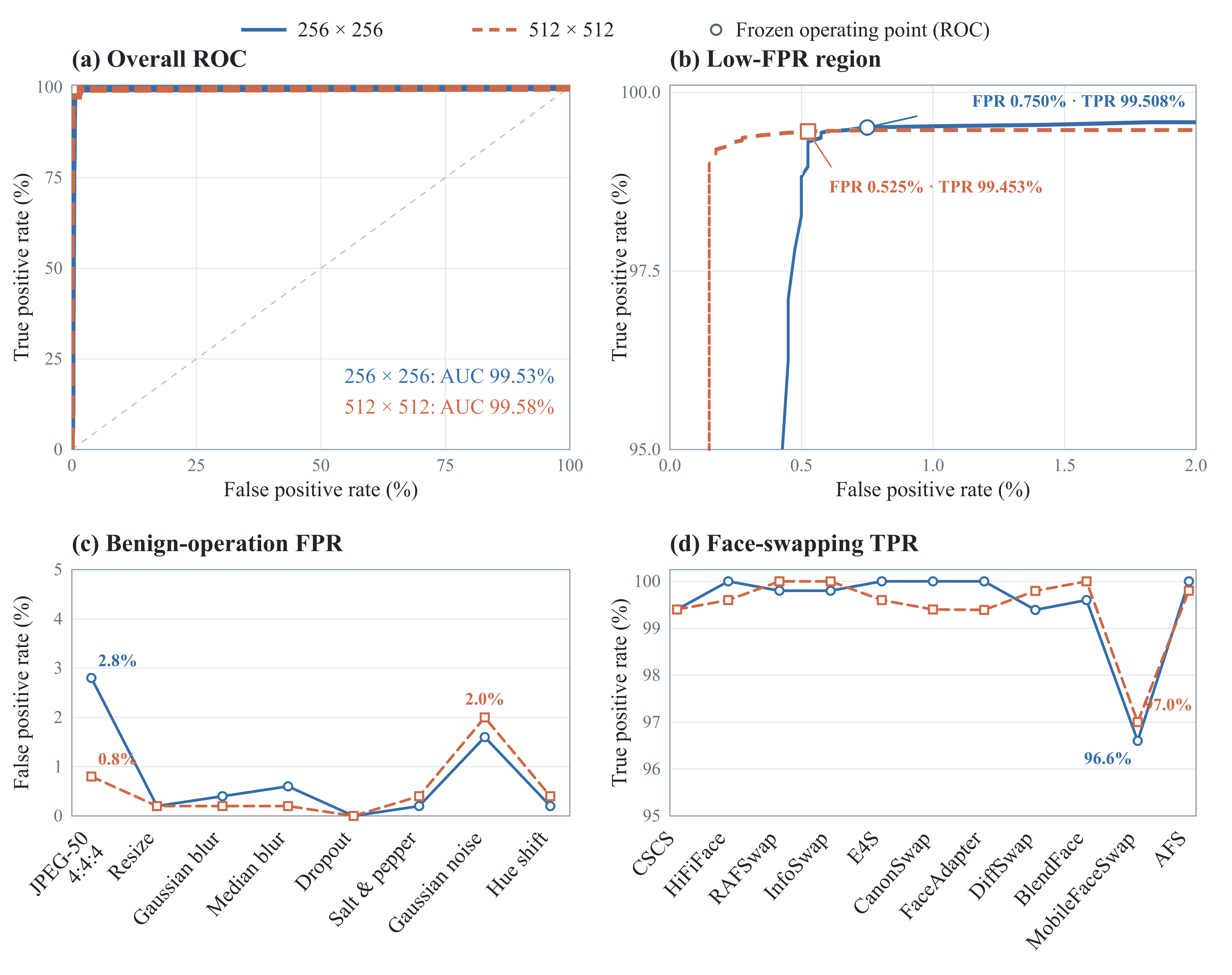}
\caption{Detection performance of GateMark at
\(256\times256\) and \(512\times512\).
(a) Overall ROC curves.
(b) Enlarged low-FPR region with markers indicating
the fixed operating points.
(c) FPRs under benign operations.
(d) TPRs across 11 face-swapping methods.}
\label{fig:gatemark_detection_analysis}
\end{figure}

However, \(W\) is not damaged by every face-swapping method. At
\(256\times256\), CSCS, RAFSwap, BlendFace, and MobileFaceSwap nearly
preserve \(W\); BlendFace and MobileFaceSwap also retain low BERs at
\(512\times512\). Such watermark-preserving cases therefore require the
identity verification performed by Gate~III.
As shown in Fig.~\ref{fig:wpe_maps}, clean images produce negligible
watermark responses, while protected and JPEG-processed images retain clear
regional complementarity. When \(W\) is disrupted, \(P_W\) becomes weak or
disappears; when it is preserved, a strong facial response remains, with
\(P_R\) staying largely stable. The response maps directly reveal where the
watermark evidence is retained or lost, providing an interpretable spatial
basis for Gate~II.

\begin{table*}[t]
\centering
\footnotesize
\renewcommand{\arraystretch}{1.15}
\setlength{\tabcolsep}{3.0pt}
\caption{Ablation study of GateMark on CelebA-HQ at
$256\times256$. BER, FPR, TPR, and AUC are reported in percent.}
\label{tab:ablation}

\begin{tabular*}{\textwidth}{
@{\extracolsep{\fill}}lccccc ccc c@{}
}
\toprule
\multirow{2}{*}{\textbf{Configuration}}
& \multicolumn{2}{c}{\textbf{Imperceptibility}}
& \multicolumn{3}{c}{\textbf{Common Distortions}}
& \multicolumn{3}{c}{\textbf{Deepfake Manipulations}}
& \textbf{Overall} \\
\cmidrule(lr){2-3}
\cmidrule(lr){4-6}
\cmidrule(lr){7-9}
\cmidrule(l){10-10}

& PSNR $\uparrow$
& SSIM $\uparrow$
& $\mathrm{BER}_R\downarrow$
& $\mathrm{BER}_W\downarrow$
& FPR $\downarrow$
& $\mathrm{BER}_R$
& $\mathrm{BER}_W$
& TPR $\uparrow$
& AUC $\uparrow$ \\
\midrule

w/o RAIC
& 41.2929 & 0.9809
& 0.0383 & 0.1053 & 1.9512
& 0.0051 & 22.9358 & 99.5401
& 99.2417 \\

w/o RGM
& 37.5513 & 0.9425
& 0.0225 & 0.0857 & 0.9024
& 0.0098 & 30.0021 & 99.0251
& 98.6015 \\

w/o spatial complementarity
& 41.2929 & 0.9809
& 0.0383 & 0.1053 & 2.5128
& 0.0051 & 22.9358 & 99.5081
& 97.1625 \\

w/o identity-consistency evidence
& 41.2929 & 0.9809
& 0.0383 & 0.1053 & 0.0000
& 0.0051 & 22.9358 & 46.6570
& 78.6622 \\

\textbf{Full GateMark}
& 41.2929 & 0.9809
& 0.0383 & 0.1053 & 0.7500
& 0.0051 & 22.9358 & 99.5081
& 99.5283 \\

\bottomrule
\end{tabular*}
\end{table*}

\begin{table}[t]
\centering
\caption{Detection Performance under Compound Distortions}
\label{tab:compound_detection}
\footnotesize
\setlength{\tabcolsep}{2pt}
\renewcommand{\arraystretch}{1.17}
\begin{tabular*}{\columnwidth}{@{\extracolsep{\fill}}llccc@{}}
\toprule
\multicolumn{2}{@{}l}{\textbf{(a) Authentic images} ($n=1{,}000$)} &
\multicolumn{3}{c@{}}{\textbf{False alarms (\%)}} \\
\cmidrule(r){1-2}\cmidrule(l){3-5}
\multicolumn{2}{@{}l}{Processing sequence} &
Gate II & Gate III & FPR $\downarrow$ \\
\midrule
\multicolumn{2}{@{}l}{Resize ($0.75\times$) $\to$ JPEG Q75}
& 0.0 & 0.4 & 0.4 \\
\multicolumn{2}{@{}l}{Gaussian blur ($\sigma=1$) $\to$ JPEG Q50}
& 1.7 & 3.3 & 5.0\\
\multicolumn{2}{@{}l}{Gaussian noise ($\sigma=0.05$) $\to$ JPEG Q50}
& 0.0 & 1.7 & 1.7 \\
\midrule
\multicolumn{2}{@{}l}{\textbf{(b) Face-swapped images} ($n=1{,}000$)} &
\multicolumn{3}{c@{}}{\textbf{Detections (\%)}} \\
\cmidrule(r){1-2}\cmidrule(l){3-5}
Before swap & After swap & Gate II & Gate III & TPR $\uparrow$ \\
\midrule
None & JPEG Q75
& 79.3 & 20.7 & 100.0 \\
None & Resize ($0.75\times$) $\to$ JPEG Q75
& 84.2 & 15.8 & 100.0 \\
JPEG Q90 & Resize ($0.75\times$) $\to$ JPEG Q75
& 85.7 & 14.3 & 100.0 \\
\bottomrule
\end{tabular*}
\end{table}

\subsection{Gate III: Identity Consistency and Overall Detection}
\label{sec:exp_detection}

\begin{figure}[!t]
    \centering
    \includegraphics[width=\columnwidth]{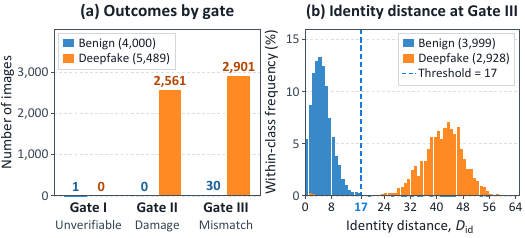}
    \caption{Gate-wise verification on CelebA-HQ at
    \(256\times256\).
    (a) Counts of unverifiable inputs at Gate~I and first
    alerts at Gates~II and~III.
    (b) Within-class distributions of identity distances for
    inputs reaching Gate~III. The dashed line marks the
    threshold \(\tau_d=17\).}
    \label{fig:gate_counts_distance}
\end{figure}

To assess the contribution of identity consistency verification,
we examine the detection results of Gates~II and~III on
CelebA-HQ at \(256\times256\).
As shown in Fig.~\ref{fig:gate_counts_distance}(a), Gate~II
flags 2,561 of the 5,489 face-swapped images based on
watermark damage. The remaining 2,928 pass the integrity
check and proceed to Gate~III.
Fig.~\ref{fig:gate_counts_distance}(b) shows the distributions
of the reliability-aware identity distance \(D_{\mathrm{id}}\)
for benign and face-swapped images reaching Gate~III.
The two distributions exhibit a clear separation.
RAIC retains the threshold \(\tau_d=17\) used for the
unweighted Hamming distance.
At this threshold, Gate~III detects 2,901 of the remaining
face swaps (99.08\%) while flagging only 30 of the 3,999
benign images (0.75\%).
These additional detections increase the overall TPR
from 46.66\% to 99.51\%.

Notably, even when both \(R\) and \(W\) are recovered
without bit errors, Gate~III detects 1,966 of 1,988
face-swapped images (98.89\%), with an FPR of 0.41\%
on benign images satisfying the same condition.
These results demonstrate the complementary role of
identity consistency verification in detecting face swaps
that preserve both watermark messages.

To evaluate the overall detection performance of GateMark,
we combine watermark integrity and identity consistency
measures into a unified anomaly score for ROC analysis.
For scoring purposes, identity extraction is attempted
regardless of the Gate~II outcome.
If identity extraction fails, \(S_3\) is set to zero solely
for scoring, while the input remains \textsc{Unverifiable}
if Gate~II raises no alert.
The normalized anomaly scores are defined as
\begin{equation}
S_2=\min\left\{
\frac{1-Q_{\mathrm{msg}}}{1-\tau_{\mathrm{msg}}},
\frac{1-Q_{\mathrm{spa}}}{1-\tau_{\mathrm{spa}}}
\right\},
\quad
S_3=\frac{D_{\mathrm{id}}}{\tau_d}.
\label{eq:gate_scores}
\end{equation}
The overall anomaly score is given by
\begin{equation}
S(Y)=
\begin{cases}
-1, & Q_1(Y)<\tau_Q,\\[2pt]
\max\{S_2,S_3\}, & Q_1(Y)\geq\tau_Q.
\end{cases}
\label{eq:final_anomaly_score}
\end{equation}
The ROC curve is obtained by varying the threshold on
\(S(Y)\) while keeping all individual gate thresholds fixed.
The decision rule \(S(Y)\geq1\) reproduces the binary
detection results of hierarchical verification, while
the individual verification outcomes are retained
for interpretation.

Table~\ref{tab:face_swap_detection} compares GateMark with
existing proactive methods and passive detectors across
11 unseen face-swapping methods on CelebA-HQ.
GateMark achieves the highest pooled AUCs of 99.53\% and
99.58\% at \(256\times256\) and \(512\times512\),
respectively.
At \(256\times256\), GateMark outperforms the best-performing
proactive baseline, SegFaceMark, by 7.16 percentage points
and also surpasses the passive detectors Effort (97.42\%)
and DFD-HR (97.62\%).
Although its watermarking networks are trained without
face-swapped samples, GateMark achieves AUCs above 99\%
for 10 of the 11 face-swapping methods at both resolutions,
demonstrating its generalization to unseen face-swapping
models.

Fig.~\ref{fig:gatemark_detection_analysis}(a)--(b) presents
the overall ROC curves and their low-FPR regions.
At the fixed operating points, GateMark achieves TPRs of
99.508\% and 99.453\% at FPRs of 0.750\% and 0.525\%
for the two resolutions, respectively.
Fig.~\ref{fig:gatemark_detection_analysis}(c)--(d) further
reports the detection performance under individual benign
distortions and face-swapping methods.
GateMark maintains low false positive rates under most
benign distortions, although JPEG compression remains
more challenging at \(256\times256\).
Among the 11 face-swapping methods, MobileFaceSwap yields
the lowest TPR at both resolutions.

We further evaluate GateMark on FFHQ without retraining or
threshold adjustment.
As shown in Table~\ref{tab:cross_dataset}, GateMark achieves
pooled AUCs of 99.36\% and 99.53\% at \(256\times256\)
and \(512\times512\), respectively, only 0.17 and 0.05
percentage points below those on CelebA-HQ, demonstrating
strong cross-dataset generalization.

\subsection{Detection under Compound Distortions}
\label{sec:compound_detection}

In open-world settings, facial images may undergo
multiple successive processing operations. We therefore
evaluate GateMark under compound distortions on CelebA-HQ
at \(256\times256\), using 1,000 protected authentic images
and 1,000 source--target pairs for face swapping.
As shown in Table~\ref{tab:compound_detection}(a),
GateMark achieves FPRs of 0.4\%, 5.0\%, and 1.7\%
when resizing, Gaussian blurring, and Gaussian noise
addition are followed by JPEG compression, respectively.
Among the three combinations, Gaussian blur followed
by JPEG compression produces the highest FPR, with
33 of the 50 false alarms occurring at Gate~III.
Taking InfoSwap as an example, we further investigate
how image processing before and after face swapping
affects detection performance.
As shown in Table~\ref{tab:compound_detection}(b),
GateMark achieves a TPR of 100\% across all three
processing sequences.
Gate~III accounts for 14.3--20.7\% of the detections
across these sequences, further demonstrating the
complementary roles of watermark integrity and
identity consistency verification under compound
distortions.

\subsection{Ablation Study}

Table~\ref{tab:ablation} presents the ablation results, with FPR
and TPR evaluated under fixed decision thresholds. Removing RAIC, including median filtering and reliability
weighting, increases the FPR from 0.75\% to 1.95\% and
reduces the AUC from 99.53\% to 99.24\%, while the TPR
remains nearly unchanged (99.51\% vs. 99.54\%).
These results indicate that RAIC primarily suppresses
false alarms under benign processing. Removing RGM reduces PSNR from 41.29 to 37.55 dB and SSIM from 0.9809 to 0.9425. Although BER under common distortions slightly improves,
AUC drops to 98.60\%, showing that RGM improves imperceptibility
while maintaining reliable recovery and detection. For
watermark-evidence verification, spatial complementarity provides
support beyond message validation: removing it makes Gate II
rely on message consistency alone, increasing FPR from 0.75\%
to 2.51\% without changing TPR. Nevertheless, reliable watermark
evidence does not necessarily imply an unchanged facial identity.
When identity-consistency evidence is removed entirely, FPR
falls to 0.00\%, but TPR drops to 46.66\% and AUC to 78.66\%.
This substantial loss highlights the complementary role of
identity verification in detecting face swaps even when the
facial watermark remains recoverable.

\section{CONCLUSION}
\label{sec:conclusion}

We presented GateMark, a protection-aware framework for blind face-swap detection in open-world settings. GateMark verifies protection from the input image alone so that the absence of its watermark is not mistaken for evidence of forgery. For protected images, the messages and spatial responses of the two watermarks provide interpretable evidence of watermark damage, while the embedded identity reference enables detection of face swaps that leave the watermark intact. Without training on face-swapped samples, GateMark generalized to 11 unseen face-swapping methods on CelebA-HQ and retained comparable detection performance on FFHQ without retraining or threshold adjustment. Future work will focus on localizing manipulated regions and verifying individual faces in multi-face images.

\end{document}